\pdfoutput=1
\documentclass[11pt]{article}

\usepackage[margin=1in]{geometry}
\usepackage{amsmath,amssymb,amsfonts,amsthm,mathtools,bm}
\usepackage{algpseudocode}
\usepackage{graphicx}
\usepackage{array}
\usepackage{booktabs}
\usepackage{multirow}
\usepackage[table]{xcolor}
\usepackage{microtype}
\usepackage{setspace}
\usepackage[font=small,labelfont=bf]{caption}
\usepackage[authoryear,round]{natbib}
\usepackage[colorlinks=true,linkcolor=blue!60!black,citecolor=blue!60!black,urlcolor=blue!60!black]{hyperref}

\theoremstyle{plain}
\newtheorem{theorem}{Theorem}
\newtheorem{lemma}{Lemma}

\newtheorem{assumption}{Assumption}

\theoremstyle{remark}
\newtheorem{remark}{Remark}

\DeclareMathOperator{\supp}{supp}

\newcommand{\E}{\mathbb{E}}
\newcommand{\Pp}{\mathbb{P}}
\newcommand{\R}{\mathbb{R}}
\newcommand{\I}{\mathbb{I}}
\newcommand{\bX}{\mathbf{X}}
\newcommand{\bx}{\mathbf{x}}
\newcommand{\btheta}{\boldsymbol{\theta}}
\newcommand{\calH}{\mathcal{H}}

\newcommand{\calS}{\mathcal{S}}

\newcommand{\calA}{\mathcal{A}}
\newcommand{\norm}[1]{\left\lVert #1 \right\rVert}

\newcounter{qbalgorithm}

\title{\textbf{GRAB: Risk-Aware Online Decision Making with High-Dimensional Covariates}}
\author{%
\begin{tabular}{ccc}
Shijie Wen$^{\dagger}$ & \hspace{1.8em}Yang Li$^{\dagger}$\hspace{1.8em} & Zemin Zheng$^{\dagger}$ \\[2pt]
\small\texttt{wenshijie@mail.ustc.edu.cn} & \small\texttt{tjly@ustc.edu.cn} & \small\texttt{zhengzm@ustc.edu.cn}
\end{tabular}\\[8pt]
\small$^{\dagger}$School of Management, University of Science and Technology of China, Hefei 230026, China%
}
\date{}

\begin{document}

\maketitle

\begin{abstract}
While most contextual bandit studies maximize expected rewards, practical personalized decision making often involves diverse risk preferences, high-dimensional covariates, and heavy-tailed noise. In this paper, we study risk-aware online decision making in high-dimensional sparse linear contextual bandits by modeling a target conditional quantile of the reward. We first establish an $\Omega(\sqrt{Ts_0})$ minimax regret lower bound, where $T$ is the horizon and $s_0$ is the sparsity level. We then propose the Greedy Risk-Aware Bandit (GRAB) algorithm, an exploration-free and sparsity-agnostic method based on high-dimensional quantile regression. Under mild regularity conditions and without noise moment assumptions, we derive a finite-horizon $\widetilde{O}(\sqrt{Ts_0})$ expected cumulative quantile regret upper bound for GRAB, with only polylogarithmic dependence on the feature dimension $d$ and arm count $K$. Under our high-dimensional scaling conditions, this upper bound matches the lower bound up to logarithmic factors, showing that purely greedy learning achieves minimax optimality across arbitrary conditional quantiles without sacrificing the leading rate under skewed or heavy-tailed outcomes. With a calibrated penalty constant under the same greedy design, numerical experiments confirm the predicted scaling and show strong gains over competing benchmarks across diverse risk levels, high dimensions, and heavy-tailed environments.

\end{abstract}

\section{Introduction}\label{sec:mc-intro}

Digital transactions, online activity logs, and electronic health records routinely capture rich individual-level data, enabling decision makers to use this information to guide their decisions and improve performance. Building on these data, personalized decision making draws on observed characteristics to select suitable actions for each individual, generating substantial value across operations, marketing, and health care. For instance, clinical dosing protocols adapt treatment to a patient's genotype and clinical profile \citep{gage2017gift}, media platforms rank content using viewing histories \citep{gomezuribe2015netflix}, and retailers target promotions using purchase records and heterogeneous customer responses \citep{rossi1996value,gopalakrishnan2021impact}. Across these applications, the core goal is to utilize individual-level information to inform sequential decision making and improve cumulative outcomes.

Contextual bandits provide a standard framework for such sequential personalized decision-making problems \citep{langford2007epoch,li2010contextual,slivkins2014similarity,simchilevi2022bypassing}. In this framework, for each arriving individual, the decision maker observes contextual information, selects an action (or arm) from a set of alternatives, and receives a reward only for the selected action. Because feedback is restricted to the chosen action, the decision maker faces a fundamental exploration--exploitation trade-off in learning an adaptive policy that optimizes cumulative performance over time. A large body of work studies parametric reward models, most notably linear and generalized linear contextual bandits, developing a variety of online learning algorithms with sharp regret guarantees \citep{abbasi2011improved,agrawal2013thompson,goldenshluger2013linear,li2017provably,bastani2020online,bastani2021mostly,ren2024dynamic}. To relax parametric restrictions and guard against model misspecification, a complementary stream investigates nonparametric contextual bandits under local smoothness or structural conditions \citep{rigollet2010nonparametric,perchet2013multi,reeve2018nearest,hu2022smooth,li2023dimension,wang2026sparkle}. Despite these substantial advances, most existing studies focus exclusively on maximizing expected rewards. This risk-neutral perspective implicitly prioritizes average outcomes alone and fails to capture the diverse risk preferences encountered in practice.

In practice, even when two decision makers completely agree on the uncertain outcomes of every option, they may still choose different actions for the same individual because they value different parts of the outcome distribution. Consider, for example, two managers planning retail promotions: a manager running routine promotions focuses on what level of net return can still be reliably maintained when demand disappoints and therefore favors a smaller-scale campaign, whereas a manager leading a major promotional event is willing to tolerate a modest baseline in pursuit of strong upside when customer response is favorable and thus prefers a larger-scale campaign. Similar trade-offs arise across other operational settings, from clinicians guarding high-risk patients against adverse outcomes \citep{xiao2019robust} to digital services controlling worst-case tail latency \citep{dean2013tail}. Personalization therefore depends not only on who is being served, but also on which side of the outcome distribution the decision maker cares about. Studies of risk-aware bandits examine quantile criteria for ordinal rewards and tail risk in non-contextual settings \citep{szorenyi2015qualitative,baudry2021optimal}, linear mean--variance and expectile criteria \citep{ji2026risk,saux2023risk}, and nonparametric allocation or online inference for general distributional functionals \citep{kock2024functional,chang2026online}. However, rather than summarizing risk through symmetric variance penalties or auxiliary risk functionals, a conditional quantile directly focuses on the specific outcome threshold that matters to the decision maker---from lower-tail downside protection to upper-tail upside potential. Adopting this perspective, we formulate a personalized online decision-making problem aimed at maximizing a user-specified conditional quantile, allowing identical contexts to admit different optimal decisions under different risk preferences.

Beyond differing risk preferences, practical online decision-making problems frequently confront challenging data environments in which observable covariates are high-dimensional and realized outcomes exhibit complex, heavy-tailed noise. Modern retail and digital platforms routinely record hundreds of customer, product, and campaign features \citep{dai2024coupon}, where unstructured learning suffers from the curse of dimensionality \citep{perchet2013multi}. To cope with high dimensionality, existing contextual bandit studies have pursued sparse linear models \citep{bastani2020online,oh2021sparsity,ren2024dynamic} as well as nonparametric dimension-reduction approaches \citep{reeve2018nearest,li2023dimension,wang2026sparkle}, yet these analyses rely on sub-Gaussian or bounded noise. Conversely, robust and heavy-tailed bandit methods---including truncation and Huber-type approaches \citep{bubeck2013bandits,shao2018almost,xue2020nearly,kang2023heavy,wang2025heavy}---mitigate extreme observations but remain anchored in expected rewards. As a result, they still require finite $(1+\epsilon)$-th moments and typically operate in low-dimensional settings. To address both high-dimensional covariates and heavy-tailed noise simultaneously, we adopt a high-dimensional sparse linear quantile regression model \citep{belloni2011quantile,tan2022highdimensional} with a shared sparse parameter across actions. Relying only on local distributional behavior around the target quantile rather than global moments, this unified framework exploits sparsity to overcome high dimensionality while naturally resisting skewed and heavy-tailed noise without requiring finite moments, including Cauchy noise.

In this paper, we study risk-aware online decision making in high-dimensional sparse linear contextual bandits. To accommodate diverse risk preferences, we model a target conditional quantile of the reward through a high-dimensional sparse linear structure. Under this framework, we first establish a minimax regret lower bound characterizing the fundamental learning limit of the problem. Building on high-dimensional quantile regression, we then propose the Greedy Risk-Aware Bandit (GRAB) algorithm, an exploration-free policy that estimates the underlying quantile parameters directly from sequentially collected data while remaining robust to heavy-tailed noise. Despite the adaptive, non-i.i.d.\ observations induced by sequential decisions, we prove that GRAB achieves a regret upper bound matching the minimax lower bound up to logarithmic factors. This minimax optimality demonstrates that risk-aware personalization in high dimensions can be achieved at the optimal statistical rate without forced exploration or moment conditions on the noise. Finally, we conduct extensive numerical experiments to illustrate the strong empirical performance of GRAB.

\subsection{Main Contributions}\label{subsec:mc-intro-contributions}

The main contributions of this paper are threefold. First, we establish a sharp minimax theory for risk-aware online decision making in high-dimensional sparse linear quantile contextual bandits, accommodating diverse risk preferences and heavy-tailed noise. On the upper-bound side, Theorem~\ref{thm:on-regret} derives a nonasymptotic $\widetilde{O}(\sqrt{Ts_0})$ expected cumulative quantile regret bound for our proposed algorithm, with only polylogarithmic dependence on the feature dimension $d$ and the number of arms $K$. This guarantee holds for any finite horizon without moment conditions on the noise, forced exploration, or prior knowledge of $s_0$, showing that moving from expected rewards to conditional quantiles incurs no loss in the leading learning rate even under skewed or heavy-tailed outcomes. To show that this rate cannot be fundamentally improved, Theorem~\ref{thm:mc-online-lower} constructs a family of hard instances with scaled asymmetric Laplace noise and obtains a matching $\Omega(\sqrt{Ts_0})$ minimax lower bound, establishing minimax optimality up to logarithmic factors.

Second, to obtain these sharp upper-bound guarantees, we develop a new high-dimensional analytical framework for extending quantile regression to adaptive online learning. Existing sparse linear bandit analyses typically rely on the global strong convexity of quadratic losses, whereas offline high-dimensional quantile regression theory relies on independent observations. In our setting, adaptive arm selection induces dependent data while the quantile objective lacks global strong convexity. We address these challenges by establishing martingale concentration bounds for the smoothed score and excess loss and combining them with local curvature induced by the conditional noise density under greedy selection. This analysis yields sharp nonasymptotic estimation guarantees in Theorem~\ref{thm:on-estimation} without sample splitting and provides a general theoretical reference for online high-dimensional quantile learning.

Third, we propose an exploration-free and sparsity-agnostic bandit algorithm, GRAB, and evaluate its finite-sample performance numerically. Following the principle of greedy learning under covariate diversity \citep{bastani2021mostly,oh2021sparsity}, GRAB requires neither forced-sampling phases nor prior knowledge of $s_0$, with theoretical regularization and smoothing rates determined solely by known problem parameters. Retaining this greedy structure and theoretical scaling with a calibrated penalty constant, numerical experiments confirm the predicted scaling behavior and demonstrate substantial gains over competing benchmarks across diverse risk levels, high-dimensional contexts, and heavy-tailed or skewed environments. Table~\ref{tab:mc-lit-comparison} summarizes our positioning relative to closely related risk-aware bandit studies.

\begin{table}[!htbp]
\centering
\caption{Risk criteria and regret guarantees in selected bandit models.}
\label{tab:mc-lit-comparison}
\linespread{1}\footnotesize
\setlength{\tabcolsep}{2.6pt}
\renewcommand{\arraystretch}{1.12}
\newcolumntype{L}[1]{>{\raggedright\arraybackslash}p{#1}}
\begin{tabular}{@{}L{.155\linewidth}L{.199\linewidth}L{.165\linewidth}L{.151\linewidth}L{.150\linewidth}>{\centering\arraybackslash}p{.122\linewidth}@{}}
\toprule
\textbf{Study} & \textbf{Bandit model} & \textbf{Criterion} & \textbf{Regret bound} & \textbf{Outcomes or scores} & \textbf{Exploration-free} \\
\midrule
\rowcolor{gray!6}
\citet{szorenyi2015qualitative} & Non-contextual & Quantile-based success probability & $\widetilde O(\sqrt{KT})$\newline (upper) & Continuous CDF & $\times$ \\
\citet{saux2023risk} & Linear contextual (low~$d$) & Expectile & $\widetilde O(d\sqrt{T})$\newline (upper) & Sub-Gaussian score & $\times$ \\
\rowcolor{gray!6}
\citet{kock2024functional} & Nonparametric contextual (low~$d$) & Functionals including quantiles & $\widetilde O(T^{1-\frac{\gamma}{2\gamma+d}})$\newline (minimax) & Bounded outcomes & $\times$ \\
\citet{ji2026risk} & Linear (low~$d$) & Mean--variance & $\widetilde O(dT^{2/3})$\newline (upper) & Gaussian noise & $\times$ \\
\addlinespace[2pt]
\rowcolor{green!6}
\textbf{This paper (GRAB)} & \textbf{Sparse linear contextual (high~$d$)} & \textbf{Conditional quantile} & $\boldsymbol{\widetilde O(\sqrt{Ts_0})}$\newline \textbf{(minimax)} & \textbf{No moment condition} & $\checkmark$ \\
\bottomrule
\end{tabular}
\end{table}

\subsection{Related Work}\label{subsec:mc-related-work}

\noindent\textit{\textbf{Risk-aware bandits.}}
Early work on non-contextual bandits considers mean--variance objectives \citep{sani2012risk}, conditional value-at-risk (CVaR) \citep{galichet2013exploration,baudry2021optimal}, and general risk functionals \citep{cassel2018general}. For ordinal rewards, \citet{szorenyi2015qualitative} use the quantile level $\tau$ to define a set $L_\tau$ of favorable outcomes. If arm $k$ yields an outcome in $L_\tau$ with probability $p_k$, its expected regret is $\rho_k=\max_{j\in[K]}p_j-p_k$. For continuous reward CDFs, we derive the gap-free QUCB bound in Table~\ref{tab:mc-lit-comparison} from the proof of their Theorem~2. We measure the gap between the conditional quantiles of the optimal and selected arms in units of reward.

More recent research has extended risk-aware learning to contextual settings. In linear bandit models, \citet{saux2023risk} analyze risk-aware learning under elicitable risk measures such as expectiles, whereas \citet{ji2026risk} study mean--variance objectives with fixed action sets under Gaussian noise. Within broader contextual frameworks that include conditional quantiles as a special case, \citet{kock2024functional} investigate nonparametric sequential treatment allocation for general distributional functionals, and \citet{chang2026online} develop online statistical inference for contextual bandits via stochastic gradient descent. Complementing these studies, our work establishes minimax cumulative regret guarantees for conditional quantile decision making in high-dimensional sparse linear contextual bandits. As summarized in Table~\ref{tab:mc-lit-comparison}, our framework simultaneously accommodates diverse risk preferences, high-dimensional covariates, and heavy-tailed noise without requiring finite moments, while achieving minimax optimality through an exploration-free, sparsity-agnostic policy.

\noindent\textit{\textbf{High-dimensional quantile regression.}}
Since the seminal work of \citet{koenker1978regression}, quantile regression has been widely used to characterize conditional distributions and handle skewed or heavy-tailed outcomes \citep{koenker2005quantile}. Driven by modern high-dimensional applications, extensive research has developed penalized quantile regression for sparse models, including $\ell_1$-penalized \citep{belloni2011quantile}, nonconvex penalized \citep{wang2012quantile}, and weighted $\ell_1$ formulations \citep{fan2014adaptive}. To improve computational scalability and analytical tractability relative to the nonsmooth check loss, recent studies have introduced convolution-smoothed quantile regression \citep{fernandes2021smoothing,he2023smoothed} and established high-dimensional estimation guarantees for its $\ell_1$-penalized variant \citep{tan2022highdimensional}. In our algorithm, we build directly on this offline $\ell_1$-penalized smoothed quantile estimator.

Transitioning from offline high-dimensional quantile regression to online contextual bandits, however, introduces substantial new challenges. Offline quantile regression theory relies on independent and identically distributed (i.i.d.) samples. In an online bandit setting, by contrast, the decision maker observes only single-arm feedback and must balance exploration and exploitation sequentially, so past rewards influence future arm selections and generate adaptively collected, non-i.i.d.\ observations. Consequently, standard offline estimation guarantees do not apply directly. Our analysis bridges this gap by establishing martingale concentration bounds tailored to adaptively selected observations under greedy quantile learning, connecting offline high-dimensional quantile estimation with minimax-optimal online decision making.

\subsection{Notation and Paper Organization}\label{subsec:mc-intro-organization}

For a positive integer $t$, let $[t]=\{1,\ldots,t\}$. For a finite set $\calA$, $|\calA|$ denotes its cardinality and $\calA^c$ denotes its complement. For a vector $v\in\R^d$, $\norm v_0$, $\norm v_1$, $\norm v_2$, and $\norm v_\infty$ denote the number of nonzero entries and the $\ell_1$, Euclidean, and maximum norms, respectively; $\supp(v)=\{j\in[d]:v_j\ne0\}$ denotes its support, and $v_{\calS}$ is the restriction of $v$ to an index set $\calS\subseteq[d]$. We write $\I(\cdot)$ for the indicator function, $(x)_+=\max\{x,0\}$ for the positive part, $\lfloor x\rfloor$ and $\lceil x\rceil$ for the floor and ceiling functions, and $\log$ for the natural logarithm. We use standard asymptotic notation $O(\cdot)$, $\Omega(\cdot)$, and $\Theta(\cdot)$, and write $\widetilde O(\cdot)$ and $\widetilde\Theta(\cdot)$ to suppress polylogarithmic factors in $(T,d,K)$; we write $a\asymp b$ if both $a=O(b)$ and $b=O(a)$, and $a\gtrsim b$ if $a=\Omega(b)$. Throughout the paper, ties in $\arg\max$ over $[K]$ are broken deterministically according to a fixed arm ordering.

The remainder of the paper is organized as follows. Section~\ref{sec:mc-formulation} formulates the high-dimensional quantile contextual bandit problem, discusses its managerial implications, and states the model assumptions. Section~\ref{sec:mc-lower} establishes the minimax regret lower bound. Section~\ref{sec:on-upper} introduces the GRAB algorithm and derives its online estimation and regret guarantees. Section~\ref{sec:on-experiments} reports numerical experiments. Section~\ref{sec:mc-conclusion} concludes. Complete technical proofs and supplementary details are deferred to the supplementary material (available upon request).

\section{Problem Formulation}\label{sec:mc-formulation}

\subsection{High-Dimensional Quantile Contextual Bandits}\label{subsec:mc-model}

In this study, we consider a high-dimensional sparse linear contextual bandit problem with a conditional quantile objective. Let $T$ denote the time horizon, $d$ the feature dimension, and $[K]=\{1,\ldots,K\}$ the arm set, with $K\ge2$. At each time step $t\in[T]$, the decision maker observes the complete context matrix $\bX_t=(\bx_{t,1},\ldots,\bx_{t,K})\in\R^{d\times K}$, where column $\bx_{t,k}\in\R^d$ records the observed features of arm $k$. For a given target quantile level $\tau\in(0,1)$, the incurred reward from arm $k\in[K]$ is modeled as
\begin{equation}\label{eq:mc-quantile-model}
 y_{t,k}=\bx_{t,k}^{\top}\btheta^*(\tau)+\varepsilon_{t,k}(\tau),
\end{equation}
where $\btheta^*(\tau)\in\R^d$ is an unknown sparse parameter vector shared across all arms, and $\varepsilon_{t,k}(\tau)$ is a random error term satisfying $\Pp\{\varepsilon_{t,k}(\tau)\le0\mid\bX_t\}=\tau$ almost surely for every $k\in[K]$. Here, $\btheta^*(\tau)$ is sparse in that only a small subset of covariates actively drives the conditional quantile. Parameter sharing across arms allows each observed reward to inform the relative quantile rankings of all available arms, while this sparse structure makes learning statistically feasible in the high-dimensional setting. For notational simplicity, we suppress the dependence of $\btheta^*$ and $\varepsilon_{t,k}$ on $\tau$ when no confusion arises.

If the conditional error density is positive near zero, then $Q_\tau(\varepsilon_{t,k}\mid\bX_t)=0$ by the centering condition. For each fixed arm $k\in[K]$, model~\eqref{eq:mc-quantile-model} then yields the conditional reward quantile $q_{\tau,k}(\bX_t):=Q_\tau(y_{t,k}\mid\bX_t)=\bx_{t,k}^{\top}\btheta^*$.\footnote{For a scalar random variable $V$, $Q_\tau(V\mid\bX_t)=\inf\{v\in\R:\Pp(V\le v\mid\bX_t)\ge\tau\}$.} Equivalently, $\bx_{t,k}^{\top}\btheta^*$ represents the reward threshold below which arm $k$'s outcome falls with probability $\tau$ given the current contexts. We assume that the contexts and errors $(\bX_t,\varepsilon_{t,1},\ldots,\varepsilon_{t,K})$ are drawn i.i.d.\ over $t\in[T]$ from a common unknown joint distribution, and we let $(\bX,\varepsilon_1,\ldots,\varepsilon_K)$ with $\bX=(\bx_1,\ldots,\bx_K)\in\R^{d\times K}$ denote a generic draw from this distribution.

\subsection{Online Decision Making}\label{subsec:mc-regret}

In round $t$, an admissible policy $\mathbf{Alg}=(\pi_1,\ldots,\pi_T)$ selects $k_t=\pi_t(\calH_t,\bX_t,U)\in[K]$ using the observed history $\calH_t=(\bX_u,k_u,y_{u,k_u})_{1\le u<t}$, the current contexts $\bX_t$, and a random seed $U$ independent of all contexts and reward errors. The history is initially empty. After selecting $k_t$, the decision maker observes only $y_{t,k_t}$.

Even for a given $\bX_t$, different histories or random seeds can lead to different choices. The distribution of $y_{t,k_t}$ conditional on $\bX_t$ alone may therefore be a mixture of arm-specific distributions.

To evaluate the chosen arm, we substitute its index $k_t$ into the quantile function defined for each fixed arm. Since $(\calH_t,U)$ is independent of the current contexts and errors, the choice $k_t$ conveys no additional information about the current errors given $(\calH_t,\bX_t)$. Consequently,
\[
 Q_\tau(y_{t,k_t}\mid\calH_t,\bX_t,k_t)
 =q_{\tau,k_t}(\bX_t)
 =\bx_{t,k_t}^{\top}\btheta^*.
\]

The decision maker fixes $\tau\in(0,1)$ before learning. A lower quantile targets a return threshold exceeded with high probability $1-\tau$. The median ($\tau=0.5$) describes typical performance, and an upper quantile emphasizes upside potential. Since $\btheta^*(\tau)$ can vary with $\tau$, two decision makers facing the same contexts and reward distributions may prefer different arms.

The objective is to maximize $\E[\sum_{t=1}^T q_{\tau,k_t}(\bX_t)]$. An oracle policy $\pi^*$ that knows $\btheta^*$ selects an arm $k_t^*\in\arg\max_{k\in[K]}q_{\tau,k}(\bX_t)$ in each round. The instantaneous quantile regret is
\[
 r_t=\max_{k\in[K]}q_{\tau,k}(\bX_t)-q_{\tau,k_t}(\bX_t)
    =q_{\tau,k_t^*}(\bX_t)-q_{\tau,k_t}(\bX_t)\ge0.
\]
Equivalently, the decision maker minimizes the expected cumulative quantile regret
\begin{equation}\label{eq:mc-regret}
 R_T(\mathbf{Alg})
 =\E\!\left[\sum_{t=1}^T r_t\right]
 =\E\!\left[\sum_{t=1}^T(\bx_{t,k_t^*}-\bx_{t,k_t})^\top\btheta^*\right],
\end{equation}
where $k_1,\ldots,k_T$ are the arms selected by $\mathbf{Alg}$ and the expectation is taken over the contexts, noise, and any algorithmic randomization.

\subsection{Management Implications}\label{subsec:mc-management-implications}

To better illustrate our model and highlight its practical relevance, we next discuss its managerial implications. Compared with conventional expected-reward bandit models, our conditional quantile formulation primarily enables sequential decisions to reflect differing risk preferences across decision makers, while also providing natural robustness to heavy-tailed outcomes.

As a concrete illustration, consider a platform manager choosing among $K$ available promotional strategies for each arriving merchant, where $\bx_{t,k}$ denotes the observed merchant and campaign features and $y_{t,k}$ is the realized net contribution after direct costs. Larger-scale promotions typically increase both expected contribution and return volatility, and realized campaign returns are often subject to heavy-tailed demand shocks that make variance-based or sub-Gaussian criteria unreliable. Even under the same reward distribution, managers with different risk preferences evaluate the available strategies differently: a risk-averse manager chooses a lower quantile level $\tau$ to safeguard a reliable lower-tail return threshold achieved with high probability $1-\tau$, whereas a risk-seeking manager willing to tolerate volatility selects a higher $\tau$ to pursue upside potential, and a manager focused on central performance selects $\tau=0.5$. Since the target parameter $\btheta^*(\tau)$ varies with $\tau$, these distinct risk preferences can lead to genuinely different optimal actions, while the conditional quantile criterion remains stable under heavy-tailed shocks as it depends solely on the local distribution around the target threshold. Here $q_{\tau,k}(\bX_t)$ describes the return from one decision. The objective sums these conditional quantiles across rounds and does not evaluate a quantile of the total return. A formalized heavy-tailed version of this example is provided in the supplementary material.

\subsection{Assumptions}\label{subsec:mc-assumptions}

Having formulated the high-dimensional quantile bandit model and its managerial motivation, we now state the key assumptions that facilitate our subsequent theoretical development. To begin with, we impose the following sub-Gaussian tail condition on the arm contexts.

\begin{assumption}[Sub-Gaussian Context]\label{ass:mc-context}
The arm contexts are uniformly $1$-sub-Gaussian in the sense that $\Pp\{|v^\top\bx_k|>\norm{v}_2 z\}\le2e^{-z^2/2}$ for all $k\in[K]$, $v\in\R^d$, and $z\ge0$.
\end{assumption}

Assumption~\ref{ass:mc-context} imposes a uniform sub-Gaussian tail bound on all one-dimensional linear projections of the arm contexts. This condition is standard in high-dimensional contextual bandits \citep{chakraborty2023thompson,ren2024dynamic} and, in contrast to the boundedness conditions imposed in earlier studies \citep{bastani2020online,oh2021sparsity}, allows unbounded covariate distributions with uniformly sub-Gaussian projections.

\begin{assumption}[Restricted Covariate Diversity]\label{ass:mc-diversity}
Let $\calS=\supp(\btheta^*)$ and define
$\mathcal C(\calS)=\{\Delta\in\R^d:\norm{\Delta_{\calS^c}}_1\le3\norm{\Delta_{\calS}}_1\}$.
For any $\btheta\in\R^d$, let $k(\btheta)\in\arg\max_{k\in[K]}\bx_k^\top\btheta$. There exists a constant $\lambda_{\mathcal C}\in(0,1]$, independent of $K,d,s_0,T$, such that
\begin{equation}\label{eq:mc-diversity-moment}
 \E\!\left[\bigl(\bx_{k(\btheta)}^\top\Delta\bigr)^2\right]
 \ge\lambda_{\mathcal C}\norm\Delta_2^2
 \qquad\text{for every }\btheta\in\R^d,\ \Delta\in\mathcal C(\calS),
\end{equation}
where the expectation is over the joint distribution of $\bX$.
\end{assumption}

Assumption~\ref{ass:mc-diversity} imposes a uniform restricted eigenvalue condition on the second-moment matrix $\E[\bx_{k(\btheta)}\bx_{k(\btheta)}^\top]$ over the sparse cone $\mathcal C(\calS)$ for every $\btheta\in\R^d$. Statistically, it ensures that the covariate distribution induced by any linear selection rule retains non-degenerate curvature along sparse error directions, playing a role analogous to covariate diversity conditions in contextual bandits \citep{bastani2021mostly,oh2021sparsity,ren2024dynamic,huang2025optimal}. Since this lower bound is confined to $\mathcal C(\calS)$, it is strictly weaker than a uniform minimum-eigenvalue condition over $\R^d$ and naturally fits high-dimensional sparse settings, holding directly under independent standard Gaussian contexts.

\begin{assumption}[Sparse Parameter in High Dimensions]\label{ass:mc-sparsity}
There exist constants $\alpha>0$ and $\varepsilon\in(0,1)$ and an integer $1\le s_0\le d$ such that $d=O(T^\alpha)$, $s_0=O(T^{1-\varepsilon})$, $\norm{\btheta^*}_0\le s_0$, and $\norm{\btheta^*}_2\le1$.
\end{assumption}

Assumption~\ref{ass:mc-sparsity} characterizes a high-dimensional sparse setting in which the feature dimension $d$ may far exceed the time horizon $T$, while the true parameter $\btheta^*$ has at most $s_0$ nonzero coordinates. Similar polynomial dimension growth, sublinear sparsity, and unit-norm normalization conditions are standard in high-dimensional statistics and sparse linear contextual bandits \citep{belloni2011quantile,bastani2020online,oh2021sparsity,tan2022highdimensional,ren2024dynamic}.

\begin{assumption}[Density Regularity]\label{ass:mc-density}
For every arm $k\in[K]$, the conditional law of $\varepsilon_k$ given $\bX$ has density $f_k(\cdot\mid\bX)$. There are positive constants $f_l$ and $l_0$, common to all arms, such that, almost surely, $f_k(0\mid\bX)\ge f_l$ and $|f_k(u\mid\bX)-f_k(0\mid\bX)|\le l_0|u|$ for all $u\in\R$.
\end{assumption}

Assumption~\ref{ass:mc-density} imposes a uniform positive lower bound and local Lipschitz continuity at zero on the conditional noise density $f_k(\cdot\mid\bX)$, ensuring local curvature of the quantile loss and controlling the smoothing bias \citep{fernandes2021smoothing,tan2022highdimensional}. Unlike standard noise conditions in contextual bandits that require sub-Gaussian noise \citep{ren2024dynamic,ji2026risk} or finite $(1+\epsilon)$-th moments \citep{kang2023heavy,wang2025heavy}, Assumption~\ref{ass:mc-density} requires no moment conditions and accommodates asymmetric, context-dependent, and heavy-tailed noise, including Student-$t$ and Cauchy distributions.

\begin{assumption}[Not Many Arms]\label{ass:mc-arms}
The number of arms satisfies $K=O(\log T)$.
\end{assumption}

Assumption~\ref{ass:mc-arms} allows the number of arms $K$ to grow at most logarithmically with the time horizon $T$. This condition generalizes the two-armed and constant-$K$ settings standard in contextual bandits \citep{rigollet2010nonparametric,goldenshluger2013linear,bastani2020online,bastani2021mostly} and aligns with the arm-scaling regime in high-dimensional contextual bandits \citep{oh2021sparsity,ren2024dynamic}, reflecting discrete action sets in operations, marketing, and clinical decision making.

\section{Fundamental Learning Limits}\label{sec:mc-lower}

In this section, we establish a minimax regret lower bound for the high-dimensional quantile contextual bandit problem formulated in Section~\ref{sec:mc-formulation}. This lower bound characterizes the fundamental learning limit that no bandit algorithm can surpass and serves as a theoretical benchmark.

\begin{theorem}[Minimax quantile regret lower bound]\label{thm:mc-online-lower}
Fix $\tau\in(0,1)$ and positive constants $\lambda_{\mathcal C}\in(0,1]$, $f_l$, and $l_0$ with $l_0\ge f_l^2/\min\{\tau,1-\tau\}$, and let $\mathcal P$ denote the class of environments satisfying the online model and Assumptions~\ref{ass:mc-context}--\ref{ass:mc-density} with these common constants. Then for all sufficiently large $T$, every admissible bandit algorithm $\mathbf{Alg}$ satisfies
\begin{equation}\label{eq:mc-online-lower-rate}
 \sup_{P\in\mathcal P}R_T(\mathbf{Alg};P)
 \ge c\,\frac{\sqrt{\tau(1-\tau)}}{f_l}
 \sqrt{Ts_0\log\!\left(\frac{ed}{s_0}\right)},
\end{equation}
where $c>0$ is a universal constant.
\end{theorem}

Theorem~\ref{thm:mc-online-lower} reveals how high dimensionality and risk preferences jointly shape the minimax regret. The leading factor $\sqrt{Ts_0\log(ed/s_0)}$ shows that the optimal regret rate is governed by the sparsity $s_0$ rather than the ambient dimension $d$, with $d$ entering only logarithmically through identifying the active covariates. Meanwhile, the prefactor $\sqrt{\tau(1-\tau)}/f_l$ reflects how the target quantile level $\tau$ and the local noise density $f_l$ jointly affect the lower bound: when $f_l$ is small relative to $\sqrt{\tau(1-\tau)}$, identifying the optimal arm becomes inherently slower, a directional pattern also reflected in our subsequent upper bound and numerical findings.

From a theoretical perspective, Theorem~\ref{thm:mc-online-lower} fills an important gap across both risk-aware and high-dimensional contextual bandits by establishing a general minimax regret lower bound for any admissible bandit algorithm. In risk-aware bandits, existing regret analyses cover quantile-based success probabilities and CVaR without covariates \citep{szorenyi2015qualitative,baudry2021optimal}, nonparametric contextual functionals whose rates deteriorate with dimension \citep{kock2024functional}, and low-dimensional linear models under expectile and mean--variance objectives \citep{saux2023risk,ji2026risk}, whereas minimax lower bounds for high-dimensional sparse quantile bandits have remained open. In contrast, for expected-reward linear contextual bandits, minimax lower bounds scale as $\Omega(\sqrt{Td})$ in low dimensions \citep{chu2011linear} and $\Omega(\sqrt{Ts_0})$ in high-dimensional sparse settings \citep{ren2024dynamic}. Theorem~\ref{thm:mc-online-lower} demonstrates that moving from expected rewards to arbitrary conditional quantiles without noise moment conditions preserves the intrinsic $\Omega(\sqrt{Ts_0})$ scaling while explicitly capturing both the logarithmic dimension dependence and the local-density effect across all admissible bandit algorithms.

Establishing Theorem~\ref{thm:mc-online-lower} presents two technical challenges beyond classical lower-bound analyses for expected-reward linear bandits: the hard noise distribution must satisfy local density regularity at an arbitrary quantile level $\tau$ while admitting a tractable Kullback--Leibler divergence under random covariates, and the information accumulated from adaptively selected arms must be controlled uniformly across all admissible bandit algorithms. To address both challenges, we construct a block-sparse hard subclass with scaled asymmetric Laplace noise that admits a global quadratic divergence bound governed by $f_l^2/\{\tau(1-\tau)\}$, and combine it with an information-theoretic reduction under adaptive arm selection. Below we outline the proof sketch of Theorem~\ref{thm:mc-online-lower}, deferring the complete proof to the supplementary material.

\emph{Proof sketch of Theorem~\ref{thm:mc-online-lower}.}
\begin{enumerate}\setlength{\itemsep}{2pt}\setlength{\parskip}{0pt}\setlength{\topsep}{3pt}
\item \emph{Hard instance construction.} We construct a family of block-sparse parameter vectors with symmetric random arm contexts and scaled asymmetric Laplace noise having density $f_l$ at zero. Under the density condition of Theorem~\ref{thm:mc-online-lower} and for all sufficiently large $T$, every instance in this hard subclass satisfies Assumptions~\ref{ass:mc-context}--\ref{ass:mc-density}.
\item \emph{Reduction to discrete identification.} Expressing the instantaneous quantile regret through the conditional expectation of the selected arm context reduces cumulative regret to directional parameter estimation as in \citet{he2022reduction} and subsequently to blockwise discrete identification. Applying Fano's inequality, or Pinsker's inequality when each block consists of a single coordinate, lower-bounds the average identification error in terms of the Kullback--Leibler divergence to the zero-parameter reference distribution.
\item \emph{Adaptive divergence bound.} Combining the chain rule for Kullback--Leibler divergence with a global quadratic divergence bound for shifted asymmetric Laplace distributions, and upper-bounding the squared linear predictor of the selected arm at each time step by its maximum across all $K$ arms, controls the accumulated information uniformly under any adaptive selection rule. Summing the resulting instantaneous regret floor over $t\in[T]$ yields the minimax regret lower bound.
\end{enumerate}

\section{The GRAB Algorithm and Theoretical Guarantees}\label{sec:on-upper}

To achieve the fundamental learning limit established in Theorem~\ref{thm:mc-online-lower}, we now develop the GRAB algorithm based on high-dimensional quantile regression and establish its theoretical guarantees. In what follows, we construct GRAB upon a regularized quantile estimator and derive an expected cumulative quantile regret upper bound that matches the minimax lower bound in Theorem~\ref{thm:mc-online-lower} up to logarithmic factors. Before presenting the algorithm and regret analysis, we first introduce the high-dimensional quantile regression estimator and establish its finite-sample estimation guarantee under adapted non-i.i.d.\ observations.

\subsection{High-Dimensional Quantile Regression with Non-i.i.d.\ Samples}\label{subsec:on-smoothing}

In offline high-dimensional quantile regression, the sparse parameter is typically estimated by minimizing the $\ell_1$-penalized check loss $\rho_\tau(u)=u\{\tau-\I(u<0)\}$ \citep{belloni2011quantile}. However, because the check loss is nondifferentiable at zero and lacks strong convexity, direct optimization is computationally demanding and theoretical analysis under dependent observations becomes challenging. To obtain a continuously differentiable convex surrogate while preserving conditional quantile targeting, smoothed quantile regression convolves the check loss with a smooth kernel density, yielding the $\ell_1$-penalized smoothed quantile regression ($\ell_1$-SQR) estimator \citep{tan2022highdimensional}. Specifically, for a smoothing bandwidth $h>0$ and a kernel density $\mathcal K$ on $\R$, let $\mathcal K_h(u)=h^{-1}\mathcal K(u/h)$ and define the smoothed check loss
\begin{equation}\label{eq:on-smoothed-loss}
 \ell_{\tau,h}(u)=(\rho_\tau*\mathcal K_h)(u)
 =\int_{\R}\rho_\tau(u-v)\mathcal K_h(v)\,dv,
 \qquad \rho_\tau(u)=u\{\tau-\I(u<0)\}.
\end{equation}
Throughout our analysis, we require $\mathcal K$ to be a symmetric probability density with finite second moment $\kappa_2=\int_{\R}u^2\mathcal K(u)\,du$, which also implies a finite first absolute moment $\kappa_1=\int_{\R}|u|\mathcal K(u)\,du\le\sqrt{\kappa_2}$. This regularity condition is mild and is readily satisfied by standard kernels such as the Gaussian, uniform, and Epanechnikov kernels.

Given the sequentially collected observations $\{(\bx_{u,k_u},y_{u,k_u})\}_{u=1}^t$ up to time step $t$, all selected arms share the common target parameter $\btheta^*$ under model~\eqref{eq:mc-quantile-model}. The empirical smoothed quantile loss on the accumulated sample is
\[
 \widehat Q_{[t],h}(\btheta)
 =\frac1t\sum_{u=1}^t
 \ell_{\tau,h}(y_{u,k_u}-\bx_{u,k_u}^\top\btheta).
\]
For $d\ge2$ and each sample size $t\ge1$, we set the regularization parameter and smoothing bandwidth as
\begin{equation}\label{eq:on-tuning}
 \lambda_t=6\sqrt{\frac{\tau(1-\tau)\log(2K)(\log d+2\log t)}{t}},
 \qquad h_t=\{4\tau(1-\tau)\}^{1/4}\sqrt{\frac{\log(4dt)}{t}},
\end{equation}
and define the online $\ell_1$-SQR estimator as a minimizer of the penalized convex objective:
\begin{equation}\label{eq:on-estimator}
 \widehat\btheta_t
 \in\arg\min_{\btheta\in\R^d}
 \left\{\widehat Q_{[t],h_t}(\btheta)
       +\lambda_t\norm{\btheta}_1\right\}.
\end{equation}
At each update, the current bandwidth $h_t$ is applied uniformly across all $t$ historical residuals, and both tuning parameters in~\eqref{eq:on-tuning} depend solely on the known problem parameters $d$, $K$, $\tau$, and $t$. Moreover, the smoothed loss~\eqref{eq:on-smoothed-loss} is convex, continuously differentiable, and $\max\{\tau,1-\tau\}$-Lipschitz, so the empirical loss $\widehat Q_{[t],h}(\btheta)$ admits the explicit gradient
\[
 \nabla\widehat Q_{[t],h}(\btheta)
 =\frac1t\sum_{u=1}^t
 \left\{\overline{\mathcal K}\!\left(
 \frac{\bx_{u,k_u}^\top\btheta-y_{u,k_u}}{h}\right)-\tau\right\}\bx_{u,k_u},
\]
where $\overline{\mathcal K}$ denotes the cumulative distribution function of $\mathcal K$.

\begin{remark}\label{rem:on-sqr-properties}
The $\ell_1$-SQR estimator~\eqref{eq:on-estimator} enjoys two key statistical properties. First, because the scalar score lies in $[-\tau,1-\tau]$ uniformly across all residuals, extreme noise cannot destabilize the gradient, yielding natural robustness to heavy tails. Second, kernel symmetry limits the smoothing bias at $\btheta^*$ to $O(h^2)$, while Assumption~\ref{ass:mc-density} ensures local curvature around $\btheta^*$. Accordingly,~\eqref{eq:on-tuning} sets $\lambda_t$ to control gradient fluctuations across $d$ features and $K$ arms and shrinks $h_t$ at rate $\sqrt{\frac{\log(4dt)}{t}}$ to keep smoothing bias negligible, using only known problem parameters without requiring $s_0$ or unknown density constants.
\end{remark}

A fundamental distinction separates the online estimation problem in~\eqref{eq:on-estimator} from classical offline high-dimensional quantile regression \citep{belloni2011quantile,tan2022highdimensional}. Whereas offline analyses rely on i.i.d.\ observations, sequential arm selection in contextual bandits makes each chosen arm $k_u$ depend on past contexts and realized rewards, yielding adapted non-i.i.d.\ observations that preclude standard i.i.d.\ estimation theory. To analyze $\widehat\btheta_t$ directly on the full non-i.i.d.\ sample without sample splitting, let $U$ denote any independent algorithmic randomization and let $\mathcal F_u=\sigma\bigl(U,(\bX_j,\varepsilon_{j,1},\ldots,\varepsilon_{j,K})_{1\le j\le u}\bigr)$ denote the information $\sigma$-field up to time step $u\ge1$, with $\mathcal F_0=\sigma(U)$. For any bandwidth $h>0$ and error vector $w\in\R^d$, define the excess loss at time step $u$ and the centered empirical excess-loss process by
\begin{equation}\label{eq:on-loss-increment}
 \Delta\ell_{u,h}(w)
 =\ell_{\tau,h}\!\left(y_{u,k_u}-\bx_{u,k_u}^{\top}(\btheta^*+w)\right)
 -\ell_{\tau,h}\!\left(y_{u,k_u}-\bx_{u,k_u}^{\top}\btheta^*\right),
\end{equation}
\begin{equation}\label{eq:on-centered-loss}
 Z_t(w)=\frac{1}{t}\sum_{u=1}^t
 \left\{\Delta\ell_{u,h}(w)
 -\E\!\left[\Delta\ell_{u,h}(w)\mid\mathcal F_{u-1}\right]\right\}.
\end{equation}
The following lemma establishes uniform concentration of the centered empirical excess-loss process $Z_t(w)$ under general adapted arm selection.

\begin{lemma}[Uniform concentration of the excess-loss process]\label{lem:on-loss-process}
Under the online model and Assumption~\ref{ass:mc-context}, suppose that $k_u$ is measurable with respect to $\mathcal F_{u-1}\vee\sigma(\bX_u)$ at each time step $u\in[t]$. For any $t\ge128s_0$, $h>0$, and $r>0$, with probability at least $1-\frac{1}{2t^2}$, every $w\in\mathcal C(\calS)$ satisfying $\norm{w}_2=r$ obeys
\begin{equation}\label{eq:on-uniform-loss}
 |Z_t(w)|\le12\max\{\tau,1-\tau\}
 \sqrt{\frac{\log(2K)\log(4dt)}{t}}\,\norm{w}_1.
\end{equation}
\end{lemma}

Lemma~\ref{lem:on-loss-process} characterizes the uniform deviation between the empirical excess loss and its predictable conditional expectation over the sparse error cone under general adapted arm selection. Specifically, the bound shows that the stochastic fluctuation scales only logarithmically with the ambient dimension $d$ and the number of arms $K$, decaying at the rate $\sqrt{\frac{\log(4dt)}{t}}$ relative to $\norm{w}_1$. Notably, unlike classical empirical-process guarantees that rely on i.i.d.\ data or sample splitting to decouple sequential dependence, this result holds directly on the full non-i.i.d.\ trajectory and imposes no positive lower bound on the smoothing bandwidth $h$. In our analysis, Lemma~\ref{lem:on-loss-process} bridges empirical and population excess risk: combining this uniform fluctuation bound with gradient concentration and the local curvature induced by Assumptions~\ref{ass:mc-diversity} and~\ref{ass:mc-density} yields the following finite-sample estimation guarantee for $\ell_1$-SQR under non-i.i.d.\ linear arm selection.

\begin{theorem}[$\ell_1$-SQR estimation with non-i.i.d.\ samples]\label{thm:on-estimation}
Suppose Assumptions~\ref{ass:mc-context}--\ref{ass:mc-density} hold with $d\ge2$ and $K\ge2$, and that at each time step $u\in[t]$, the selected arm satisfies $k_u\in\arg\max_{k\in[K]}\bx_{u,k}^\top\widetilde\btheta_{u-1}$ for some $\mathcal F_{u-1}$-measurable vector $\widetilde\btheta_{u-1}\in\R^d$. Let $\widehat\btheta_t$ be the $\ell_1$-SQR estimator in~\eqref{eq:on-estimator} with tuning parameters~\eqref{eq:on-tuning}. Then there exist constants $C',C>0$, where $C'$ depends only on the density, kernel, and diversity constants and $C$ depends only on $\lambda_{\mathcal C}$, such that for every sample size $t\ge C' s_0(\log K)^2\log(4dt)$, with probability at least $1-\frac{3}{t^2}$,
\begin{equation}\label{eq:on-estimation-rate}
 \norm{\widehat\btheta_t-\btheta^*}_2
 \le C\,\frac{\max\{\tau,1-\tau\}}{f_l}\sqrt{\frac{s_0\,\log K\,\log(4dt)}{t}}.
\end{equation}
\end{theorem}

Theorem~\ref{thm:on-estimation} establishes a sharp nonasymptotic estimation guarantee for high-dimensional $\ell_1$-SQR under non-i.i.d.\ observations and is of independent statistical interest. From a literature perspective, this result advances both high-dimensional quantile regression and online bandit estimation. Existing guarantees for high-dimensional quantile regression and $\ell_1$-SQR rely on i.i.d.\ samples \citep{belloni2011quantile,tan2022highdimensional}, while existing high-dimensional bandit estimation bounds focus on quadratic Lasso estimators under light-tailed noise and frequently use forced sampling or sample splitting to decouple sequential dependence \citep{bastani2020online,oh2021sparsity,ren2024dynamic}. By contrast, Theorem~\ref{thm:on-estimation} utilizes the entire adapted history without sample splitting and achieves the optimal high-dimensional estimation rate under heavy-tailed noise without requiring finite moments. To establish this result, the proof localizes the estimation error via convexity of the penalized objective by combining gradient concentration, local curvature from the conditional noise density, and the uniform excess-loss bound in Lemma~\ref{lem:on-loss-process}. Complete technical details and explicit constants are deferred to the supplementary material.

\begin{remark}\label{rem:on-bandwidth}
In Theorem~\ref{thm:on-estimation}, the prefactor $\frac{\max\{\tau,1-\tau\}}{f_l}$ reflects how the target quantile level $\tau$ and local density lower bound $f_l$ affect estimation accuracy, with slower convergence when $f_l$ is small, consistent in direction with Theorem~\ref{thm:mc-online-lower}. The sample-size requirement $t\ge C' s_0(\log K)^2\log(4dt)$ ensures that the smoothing bias is negligible and that the estimation error enters the local curvature region, mirroring standard minimum sample-size conditions in greedy contextual bandits and high-dimensional quantile regression \citep{bastani2021mostly,oh2021sparsity,tan2022highdimensional}. Furthermore, both Theorem~\ref{thm:on-estimation} and our subsequent regret upper bound remain valid for any deterministic bandwidth $0<h\le h_t$, imposing no positive lower bound on $h$.
\end{remark}

\subsection{The GRAB Algorithm}\label{subsec:on-policy}

Building directly on the $\ell_1$-SQR estimation framework in Section~\ref{subsec:on-smoothing}, we now present the Greedy Risk-Aware Bandit (GRAB) algorithm, summarized in Algorithm~\ref{alg:on-greedy-sqr}. Starting from the zero initialization $\widehat\btheta_0=0$, at each time step the algorithm observes the arriving context matrix $\bX_t$ and selects an arm $k_t\in\arg\max_{k\in[K]}\bx_{t,k}^\top\widehat\btheta_{t-1}$ that maximizes the estimated conditional $\tau$-quantile reward. Upon observing the realized outcome $y_{t,k_t}$, GRAB appends $(\bx_{t,k_t},y_{t,k_t})$ to the historical dataset, sets the tuning parameters $(\lambda_t,h_t)$ via~\eqref{eq:on-tuning}, and updates the parameter estimate $\widehat\btheta_t$ by solving the convex $\ell_1$-SQR problem~\eqref{eq:on-estimator} with a smoothing kernel $\mathcal K$ satisfying the regularity condition in Section~\ref{subsec:on-smoothing}.

\par\medskip
\begingroup
\refstepcounter{qbalgorithm}\label{alg:on-greedy-sqr}
\begin{center}
\begin{minipage}{0.98\textwidth}
\linespread{1}\small
\setlength{\abovedisplayskip}{4pt}
\setlength{\belowdisplayskip}{4pt}
\hrule\medskip
\textbf{Algorithm \theqbalgorithm: Greedy Risk-Aware Bandit (GRAB)}
\smallskip
\algrenewcommand{\algorithmicrequire}{\textbf{Input:}}
\algrenewcommand{\algorithmicensure}{\textbf{Output:}}
\begin{algorithmic}[1]
\Require Feature dimension $d\ge2$, number of arms $K$, target quantile level $\tau\in(0,1)$, and smoothing kernel $\mathcal K$.
\State Initialize $\widehat\btheta_0\gets0$.
\For{$t=1,2,\ldots$}
 \State Observe context matrix $\bX_t=(\bx_{t,1},\ldots,\bx_{t,K})$.
 \State Select arm $k_t\in\operatorname*{arg\,max}_{k\in[K]}\bx_{t,k}^\top\widehat\btheta_{t-1}$.
 \State Observe reward $y_{t,k_t}$ and append $(\bx_{t,k_t},y_{t,k_t})$ to the history.
 \State Set regularization parameter $\lambda_t$ and bandwidth $h_t$ via~\eqref{eq:on-tuning}.
 \State Update $\widehat\btheta_t$ by solving~\eqref{eq:on-estimator} using all $t$ accumulated observations.
\EndFor
\Ensure Sequence of selected arms $\{k_t\}_{t\ge1}$.
\end{algorithmic}
\medskip\hrule
\end{minipage}
\end{center}
\endgroup
\medskip

GRAB extends the regularized greedy paradigm studied in expected-reward contextual bandits \citep{bastani2021mostly,oh2021sparsity} to high-dimensional risk-aware decision making. Unlike classical bandit algorithms that rely on forced-sampling phases or explicit exploration bonuses, GRAB operates in a completely exploration-free manner. This design is enabled by the restricted covariate diversity condition in Assumption~\ref{ass:mc-diversity}: natural variation across arriving contexts ensures that the sequentially collected observations remain sufficiently informative to estimate $\btheta^*$, even when certain arms are selected infrequently. Moreover, by avoiding scheduled exploration and operating directly on the full accumulated history without sample splitting, this purely greedy mechanism keeps the algorithm simple to implement and well suited for routine online operations.

\begin{remark}\label{rem:on-greedy-practical}
From a practical deployment perspective, two structural features of GRAB are particularly valuable. First, eliminating explicit exploration is especially important in high-stakes operational settings where intentionally testing suboptimal actions incurs direct downside costs. In personalized clinical care, for example, assigning a high-risk patient to a treatment with a weaker estimated lower-tail outcome solely to gather data raises serious ethical and regulatory barriers \citep{bastani2021mostly}. Likewise, in retail promotion planning or online lending, deliberately routing merchants or borrowers to offers with unfavorable tail-return profiles exposes the platform to avoidable losses and user friction. By always selecting the action with the highest estimated conditional $\tau$-quantile, GRAB avoids intentional downside exposure while learning seamlessly from the natural diversity of arriving contexts. Second, GRAB is sparsity-agnostic because its theoretical schedule in~\eqref{eq:on-tuning} depends only on the known problem parameters $d$, $K$, $\tau$, and $t$, removing the need to pre-specify the unknown sparsity $s_0$ or unknown density constants. In empirical implementations, preserving this greedy structure and theoretical scaling while calibrating the leading penalty constant further improves finite-sample efficiency, as illustrated in Section~\ref{sec:on-experiments}.
\end{remark}

\subsection{Regret Upper Bound}\label{subsec:on-guarantees}

Building on the estimation guarantee in Section~\ref{subsec:on-smoothing} and the GRAB algorithm in Section~\ref{subsec:on-policy}, we now establish a finite-sample cumulative quantile regret upper bound for GRAB. Because Algorithm~\ref{alg:on-greedy-sqr} selects $k_t\in\arg\max_{k\in[K]}\bx_{t,k}^\top\widehat\btheta_{t-1}$ based on the past history, it directly satisfies the linear arm-selection condition of Theorem~\ref{thm:on-estimation} at every step. By the definition of $k_t$, the instantaneous quantile regret satisfies
\[
 r_t=(\bx_{t,k_t^*}-\bx_{t,k_t})^\top\btheta^*
 \le(\bx_{t,k_t^*}-\bx_{t,k_t})^\top(\btheta^*-\widehat\btheta_{t-1})
 \le2\max_{k\in[K]}\bigl|\bx_{t,k}^\top(\widehat\btheta_{t-1}-\btheta^*)\bigr|.
\]
Under Assumption~\ref{ass:mc-context}, this implies $\E[r_t\mid\mathcal F_{t-1}]\le4\sqrt{\log(2K)}\norm{\widehat\btheta_{t-1}-\btheta^*}_2$. Combining this instantaneous regret bound with the high-probability estimation guarantees of Theorem~\ref{thm:on-estimation}, while bounding the early time steps and low-probability failure events uniformly, establishes the following result.

\begin{theorem}[Regret upper bound]\label{thm:on-regret}
Suppose Assumptions~\ref{ass:mc-context}--\ref{ass:mc-density} hold and run Algorithm~\ref{alg:on-greedy-sqr} with $d\ge2$ and $K\ge2$. Then for every $T\ge3$,
\begin{equation}\label{eq:on-regret-finite}
 R_T(\mathbf{Alg})\le C_0\max\{\tau,1-\tau\}[\log(2K)]^{3/2}\sqrt{Ts_0\log(4dT)},
\end{equation}
where $C_0>0$ is a constant depending only on the density, kernel, and diversity constants.
\end{theorem}

Theorem~\ref{thm:on-regret} provides a nonasymptotic expected cumulative quantile regret bound valid for every horizon $T\ge3$, with its complete proof and an explicit expression for $C_0$ deferred to the supplementary material. Under Assumptions~\ref{ass:mc-sparsity} and~\ref{ass:mc-arms} with $d\ge2$, taking the supremum over the fixed-constant environment class $\mathcal P$ of Theorem~\ref{thm:mc-online-lower} yields $\sup_{P\in\mathcal P}R_T(\mathbf{Alg};P)=\widetilde O(\sqrt{Ts_0})$. This upper bound avoids polynomial dependence on the ambient dimension $d$ and matches the $\Omega(\sqrt{Ts_0})$ minimax lower bound in Theorem~\ref{thm:mc-online-lower} up to logarithmic factors in $T$, establishing that GRAB is minimax optimal on $\mathcal P$ at the rate $\widetilde\Theta(\sqrt{Ts_0})$. Furthermore, the prefactor in~\eqref{eq:on-regret-finite} reflects how the target quantile level $\tau$ and local density regularity influence regret through $\max\{\tau,1-\tau\}$ and $C_0$, exhibiting slower learning when $f_l$ is small, consistent in direction with Section~\ref{sec:mc-lower}.

Compared with existing regret upper bounds across both risk-aware and high-dimensional contextual bandits, Theorem~\ref{thm:on-regret} delivers substantial theoretical advances. Within the risk-aware contextual bandit literature, existing upper bounds either scale linearly with the ambient dimension $d$ under strongly convex or Gaussian risk models, such as $\widetilde O(d\sqrt{T})$ for linear expectiles \citep{saux2023risk} and $\widetilde O(dT^{2/3})$ for linear mean--variance objectives \citep{ji2026risk}, or suffer the nonparametric curse of dimensionality $\widetilde O(T^{1-\gamma/(2\gamma+d)})$ under bounded outcomes \citep{kock2024functional}. To the best of our knowledge, Theorem~\ref{thm:on-regret} establishes the first minimax-optimal regret upper bound for high-dimensional conditional quantile contextual bandits, reducing the dependence on $d$ to logarithmic. Relative to high-dimensional sparse linear bandits for expected rewards under squared loss and sub-Gaussian noise \citep{bastani2020online,oh2021sparsity,ren2024dynamic}, Theorem~\ref{thm:on-regret} further shows that the minimax-optimal $\widetilde O(\sqrt{Ts_0})$ rate extends to arbitrary conditional quantiles without global strong convexity, light-tailed noise, or margin conditions.

Finally, the median case $\tau=\frac{1}{2}$ provides a sharp theoretical benchmark against expected-reward bandits. Here Algorithm~\ref{alg:on-greedy-sqr} specializes to online $\ell_1$-penalized smoothed median regression, $\max\{\tau,1-\tau\}$ attains its minimum $\frac{1}{2}$, and Theorem~\ref{thm:on-regret} yields an $\widetilde O(\sqrt{Ts_0})$ median regret bound. When the noise is conditionally symmetric with a finite first moment, the conditional mean coincides with the conditional median for every arm, so this $\widetilde O(\sqrt{Ts_0})$ bound applies directly to expected-reward regret even when the variance is infinite; moreover, when the first moment fails to exist, the median regret remains well defined and continues to satisfy Theorem~\ref{thm:on-regret}.

\section{Numerical Experiments}\label{sec:on-experiments}

In this section, we evaluate the empirical performance of GRAB through numerical experiments. We first examine how cumulative regret scales with the feature dimension $d$, the active sparsity $s$, and the number of arms $K$. We then assess distributional robustness at the median and adaptation to diverse risk preferences across non-median quantile levels. We begin by describing the experimental setup, benchmark algorithms, and implementation details.

\subsection{Experimental Setup}\label{subsec:on-sim-setup}

\paragraph{Simulation design.}
Across all experiments, each arm context takes the form $\bx_{t,k}=(1,u_{t,k},\mathbf v_{t,k})\in\R^d$, where $u_{t,k}\sim\mathrm{Unif}[-1,1]$ governs both location and scale, and $\mathbf v_{t,k}\sim N(0,I_{d-2})$ consists of independent standard Gaussian features. Given $s$ active slope coordinates, with default $s=9$, rewards are generated from the location--scale model
\begin{equation}\label{eq:on-sim-fixedlaw}
 \mu(\bx)=0.35u+\sqrt{1-0.35^2}\,\frac{\sum_{j=1}^{s-1}v_j}{\sqrt{s-1}},
 \qquad y=0.4\{\mu(\bx)+(1+0.5u)\zeta\},
\end{equation}
where the innovation $\zeta$ follows one of four noise distributions: standard Gaussian $N(0,1)$, strongly right-skewed $(e^{0.8Z}-1)/0.8$ with $Z\sim N(0,1)$, strongly left-skewed $-(e^{0.8Z}-1)/0.8$, or heavy-tailed symmetric Student $t_{1.5}$ rescaled to match the standard Gaussian density at zero. Under the two symmetric noise distributions, the median-optimal arm at $\tau=0.5$ coincides with the expected-reward optimal arm. By contrast, when the noise is skewed or when $\tau\in\{0.2,0.8\}$, the conditional quantile ranking diverges from the expected-reward ranking, and varying $\tau$ induces distinct optimal arms. Each experimental configuration uses 20 paired replications with common random numbers, and each algorithm observes only the reward of its selected arm. Throughout this section, $R_t^\tau$ denotes the Monte Carlo average of the cumulative quantile regret~\eqref{eq:mc-regret} up to time step $t$ at target level $\tau$, with total cumulative regret $R_T^\tau$ over the time horizon $T=8{,}000$. All trajectory figures plot mean cumulative regret $R_t^\tau$ with 95\% confidence bands, and all tables report mean cumulative regret $R_T^\tau$ plus or minus one standard error with the lowest value in each row highlighted in bold.

\paragraph{Benchmark algorithms.}
Because no existing contextual bandit algorithm simultaneously addresses high-dimensional covariates, arbitrary conditional quantile objectives, and heavy-tailed noise, no directly matched baseline is available for our setting. We therefore compare GRAB against three representative algorithms from adjacent literatures. First, \emph{SGD-QR} \citep{chang2026online} is a low-dimensional online stochastic gradient descent algorithm that targets the same conditional $\tau$-quantile. Second, \emph{SA-Lasso Bandit} \citep{oh2021sparsity} is a high-dimensional sparse linear contextual bandit designed for expected rewards under light-tailed noise. Third, \emph{Hvt-UCB} \citep{wang2025heavy} is a low-dimensional Huber-regression upper confidence bound algorithm tailored to heavy-tailed expected-reward linear bandits under finite $(1+\epsilon)$-th moments. Together, these three benchmarks enable a structured evaluation of GRAB across three distinct dimensions: high-dimensional scalability, adaptation to diverse risk preferences, and robustness to heavy-tailed and skewed noise.

\paragraph{Implementation details.}
In high-dimensional contextual bandits and smoothed quantile regression, theoretical regularization constants derived from worst-case concentration bounds are often conservative in practice. Following standard empirical practice \citep{bastani2020online,oh2021sparsity,tan2022highdimensional,ren2024dynamic}, we preserve the theoretical scaling of~\eqref{eq:on-tuning} and calibrate only the leading penalty constant, while imposing a small bandwidth floor to ensure numerical stability. Specifically, across all experiments, GRAB runs Algorithm~\ref{alg:on-greedy-sqr} with a Gaussian kernel and the schedule
\begin{equation}\label{eq:on-sim-tuning}
 \begin{aligned}
 \lambda_t
 &=0.12\sqrt{2\{\log(2K)+1\}}\,
 \sqrt{\frac{\tau(1-\tau)(\log d+2\log t)}{t}},\\
 h_t
 &=\max\!\left\{0.05,\,[4\tau(1-\tau)]^{1/4}\sqrt{\frac{\log(4dt)}{t}}\right\},
 \end{aligned}
\end{equation}
where the leading constant $0.12$ is calibrated on an independent validation set and held fixed across all evaluations. For a fair comparison, all three benchmark algorithms follow their published update rules with well-calibrated hyperparameters held fixed throughout all experiments.

\subsection{Parameter Scaling}\label{subsec:on-sim-scaling}

\begin{figure}[!htbp]
\centering
\includegraphics[width=0.92\linewidth]{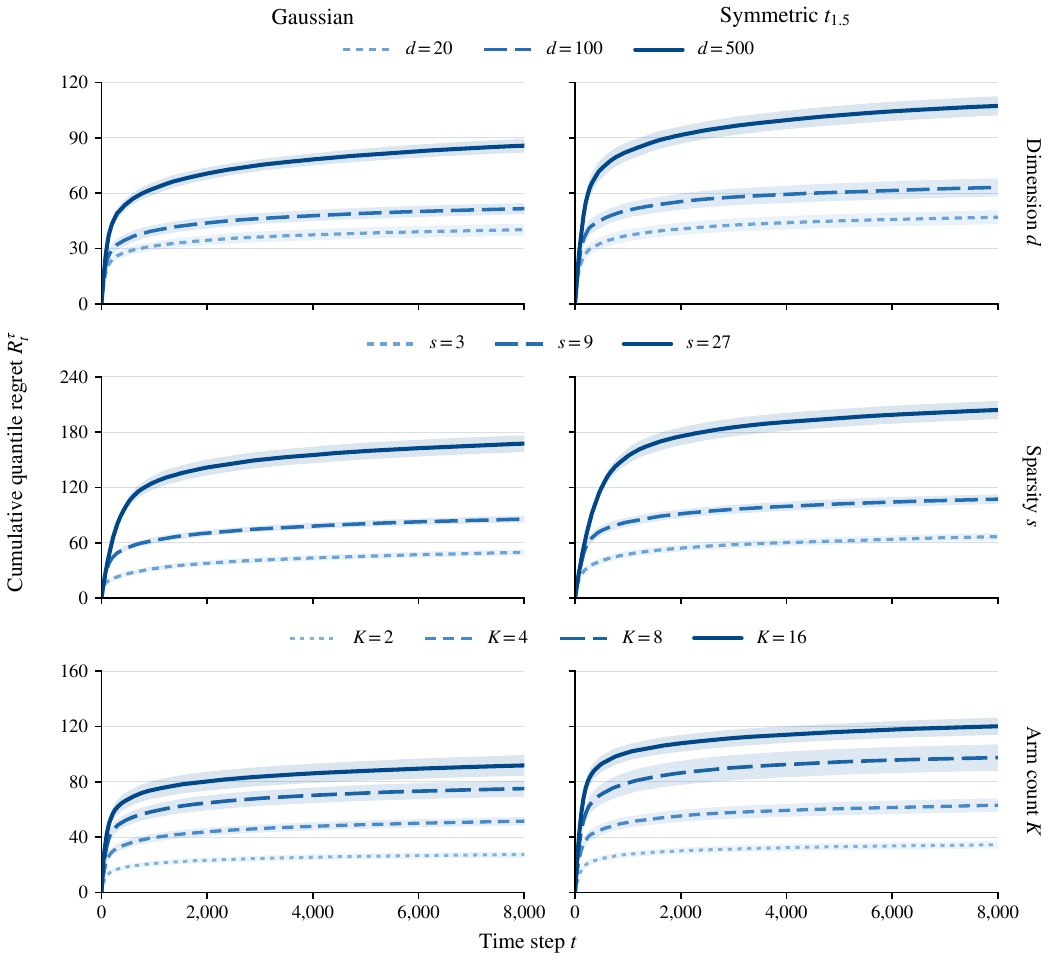}
\caption{Cumulative median regret trajectories of GRAB across $d$, $s$, and $K$.}
\label{fig:on-sim-scaling}
\end{figure}

To examine the finite-sample scaling behavior of the calibrated GRAB policy without objective misalignment, we fix the median target $\tau=0.5$ and horizon $T=8{,}000$ under Gaussian and symmetric $t_{1.5}$ noise, where expected-reward and median optimal arms coincide, and vary $d$, $s$, and $K$ separately. Figure~\ref{fig:on-sim-scaling} displays the cumulative regret trajectories $R_t^\tau$ of GRAB across all three scaling experiments, while Table~\ref{tab:on-sim-scaling} reports the cumulative regret $R_T^\tau$ across all four algorithms.

\paragraph{Ambient dimension $d$.}
The top panel of Figure~\ref{fig:on-sim-scaling} and Table~\ref{tab:on-sim-scaling} expand the feature dimension over $d\in\{20,100,500\}$ at $s=9$ and $K=4$ by appending irrelevant Gaussian features. Under Gaussian noise, although SA-Lasso Bandit and Hvt-UCB slightly lead at $d=20$, GRAB overtakes all benchmarks by $d=100$ and widens its advantage sharply at $d=500$, lowering cumulative regret by 47\% relative to SA-Lasso Bandit, 82\% relative to Hvt-UCB, and 89\% relative to SGD-QR. Under symmetric $t_{1.5}$ noise, GRAB achieves the lowest cumulative regret at every dimension, reducing cumulative regret at $d=500$ by 89\% relative to SGD-QR and by roughly 94\% relative to both Hvt-UCB and SA-Lasso Bandit. Overall, as $d$ increases from 20 to 500, GRAB's cumulative regret roughly doubles whereas the low-dimensional benchmarks grow by more than an order of magnitude, confirming the weak dimension dependence predicted by our theory.

\paragraph{Active sparsity $s$.}
The middle panel of Figure~\ref{fig:on-sim-scaling} and Table~\ref{tab:on-sim-scaling} fix $d=500$ and $K=4$ while varying the active sparsity over $s\in\{3,9,27\}$ at constant signal strength. GRAB achieves the lowest cumulative regret across all six configurations by wide margins against every benchmark. Under Gaussian noise, GRAB reduces cumulative regret relative to SA-Lasso Bandit by 62\% at $s=3$, 47\% at $s=9$, and 24\% at $s=27$, while outperforming Hvt-UCB and SGD-QR by factors of three to sixteen. Under symmetric $t_{1.5}$ noise, GRAB reduces cumulative regret by 78\% to 93\% relative to SGD-QR and by roughly 88\% to 96\% relative to Hvt-UCB and SA-Lasso Bandit across all sparsity levels. In contrast to its mild sensitivity to $d$, GRAB's cumulative regret grows clearly with $s$ before flattening, confirming that learning difficulty is governed by effective sparsity rather than ambient dimension, in line with our theory.

\paragraph{Number of arms $K$.}
The bottom panel of Figure~\ref{fig:on-sim-scaling} and Table~\ref{tab:on-sim-scaling} vary the number of arms over $K\in\{2,4,8,16\}$ at $d=100$ and $s=9$ using nested arm sets. GRAB achieves the lowest cumulative regret across all eight configurations. Under Gaussian noise, GRAB consistently lowers cumulative regret by more than 21\% relative to SA-Lasso Bandit, roughly 60\% relative to Hvt-UCB, and over 75\% relative to SGD-QR across every arm count. Under symmetric $t_{1.5}$ noise, GRAB cuts cumulative regret by over 71\% relative to SGD-QR and by more than 91\% relative to both Hvt-UCB and SA-Lasso Bandit at every value of $K$, while its trajectories flatten rapidly. Overall, expanding $K$ from 2 to 16 produces only mild growth in cumulative regret in this finite-$K$ setting, illustrating that parameter sharing across arms enables efficient exploration-free learning.

\begin{table}[!htbp]
\centering
\caption{Cumulative median regret $R_T^\tau$ across feature dimension $d$, active sparsity $s$, and number of arms $K$ ($T=8{,}000$, $\tau=0.5$).}
\label{tab:on-sim-scaling}
\small\setlength{\tabcolsep}{5pt}\renewcommand{\arraystretch}{1.06}
\begin{tabular}{@{}lcrrrr@{}}
\toprule
Noise distribution & Setting & GRAB & SGD-QR & SA-Lasso Bandit & Hvt-UCB \\
\midrule
\multicolumn{6}{@{}l}{\textit{Feature dimension $d$ ($K=4$, $s=9$)}} \\
\addlinespace[2pt]
Gaussian & $d=20$ & 40.17 $\pm$ 1.58 & 60.52 $\pm$ 1.53 & \textbf{28.61 $\pm$ 1.19} & 31.45 $\pm$ 1.14 \\
 & $d=100$ & \textbf{51.59 $\pm$ 1.45} & 209.43 $\pm$ 2.61 & 67.19 $\pm$ 1.92 & 129.09 $\pm$ 1.88 \\
 & $d=500$ & \textbf{85.74 $\pm$ 1.78} & 810.07 $\pm$ 8.17 & 162.90 $\pm$ 2.80 & 467.32 $\pm$ 3.99 \\
\addlinespace[2pt]
Symmetric $t_{1.5}$ & $d=20$ & \textbf{46.94 $\pm$ 1.81} & 65.88 $\pm$ 1.78 & 436.32 $\pm$ 55.58 & 230.46 $\pm$ 16.27 \\
 & $d=100$ & \textbf{63.13 $\pm$ 2.35} & 238.90 $\pm$ 3.67 & 1{,}033.97 $\pm$ 80.08 & 810.97 $\pm$ 30.71 \\
 & $d=500$ & \textbf{107.31 $\pm$ 2.50} & 965.79 $\pm$ 10.20 & 1{,}948.89 $\pm$ 62.91 & 1{,}756.78 $\pm$ 28.37 \\
\midrule
\multicolumn{6}{@{}l}{\textit{Active sparsity $s$ ($d=500$, $K=4$)}} \\
\addlinespace[2pt]
Gaussian & $s=3$ & \textbf{49.61 $\pm$ 1.56} & 822.32 $\pm$ 7.96 & 129.16 $\pm$ 2.55 & 477.11 $\pm$ 4.17 \\
 & $s=9$ & \textbf{85.74 $\pm$ 1.78} & 810.07 $\pm$ 8.17 & 162.90 $\pm$ 2.80 & 467.32 $\pm$ 3.99 \\
 & $s=27$ & \textbf{167.59 $\pm$ 4.34} & 812.07 $\pm$ 7.72 & 219.37 $\pm$ 4.63 & 469.20 $\pm$ 4.78 \\
\addlinespace[2pt]
Symmetric $t_{1.5}$ & $s=3$ & \textbf{66.62 $\pm$ 1.96} & 943.59 $\pm$ 10.96 & 1{,}859.46 $\pm$ 69.36 & 1{,}776.16 $\pm$ 30.08 \\
 & $s=9$ & \textbf{107.31 $\pm$ 2.50} & 965.79 $\pm$ 10.20 & 1{,}948.89 $\pm$ 62.91 & 1{,}756.78 $\pm$ 28.37 \\
 & $s=27$ & \textbf{204.04 $\pm$ 4.69} & 936.69 $\pm$ 10.27 & 1{,}911.16 $\pm$ 81.16 & 1{,}756.06 $\pm$ 34.18 \\
\midrule
\multicolumn{6}{@{}l}{\textit{Number of arms $K$ ($d=100$, $s=9$)}} \\
\addlinespace[2pt]
Gaussian & $K=2$ & \textbf{27.47 $\pm$ 1.09} & 113.04 $\pm$ 1.84 & 36.04 $\pm$ 1.21 & 68.57 $\pm$ 1.76 \\
 & $K=4$ & \textbf{51.59 $\pm$ 1.45} & 209.43 $\pm$ 2.61 & 67.19 $\pm$ 1.92 & 129.09 $\pm$ 1.88 \\
 & $K=8$ & \textbf{75.12 $\pm$ 2.82} & 302.32 $\pm$ 3.20 & 95.74 $\pm$ 2.65 & 185.94 $\pm$ 4.02 \\
 & $K=16$ & \textbf{91.88 $\pm$ 3.57} & 379.62 $\pm$ 4.38 & 120.47 $\pm$ 4.28 & 226.84 $\pm$ 2.16 \\
\addlinespace[2pt]
Symmetric $t_{1.5}$ & $K=2$ & \textbf{34.54 $\pm$ 1.30} & 126.83 $\pm$ 2.76 & 568.74 $\pm$ 39.65 & 452.94 $\pm$ 12.96 \\
 & $K=4$ & \textbf{63.13 $\pm$ 2.35} & 238.90 $\pm$ 3.67 & 1{,}033.97 $\pm$ 80.08 & 810.97 $\pm$ 30.71 \\
 & $K=8$ & \textbf{97.54 $\pm$ 4.55} & 347.05 $\pm$ 5.81 & 1{,}479.31 $\pm$ 82.45 & 1{,}151.90 $\pm$ 38.26 \\
 & $K=16$ & \textbf{120.16 $\pm$ 2.98} & 420.36 $\pm$ 5.77 & 1{,}648.24 $\pm$ 78.04 & 1{,}370.78 $\pm$ 33.48 \\
\bottomrule
\end{tabular}
\end{table}

\subsection{Robustness and Risk Preferences}\label{subsec:on-sim-tails}

\begin{figure}[!htbp]
\centering
\includegraphics[width=\linewidth]{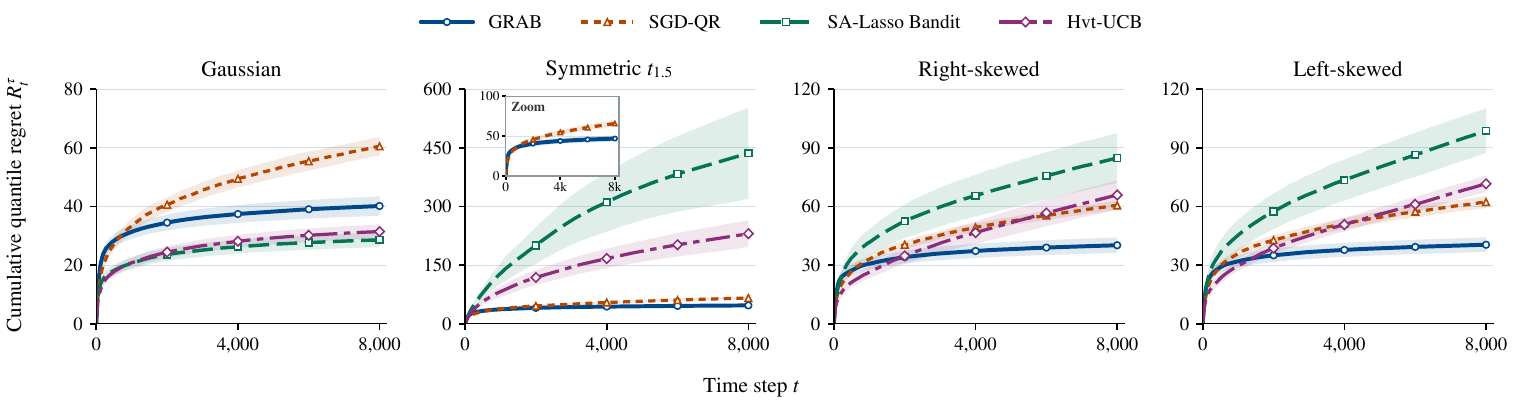}
\caption{Cumulative median regret across noise distributions.}
\label{fig:on-sim-robustness}
\end{figure}

\begin{figure}[!htbp]
\centering
\includegraphics[width=\linewidth]{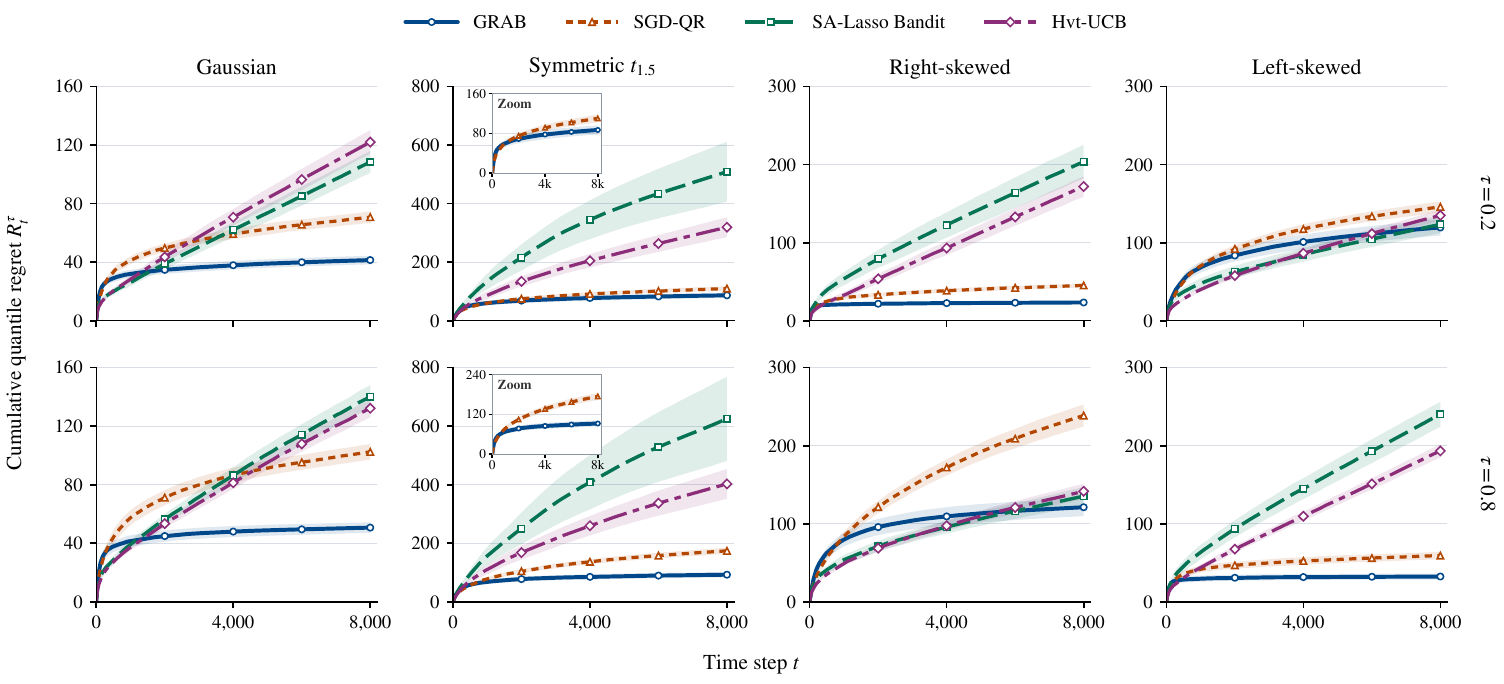}
\caption{Cumulative quantile regret at $\tau\in\{0.2,0.8\}$ across noise distributions.}
\label{fig:on-sim-preferences}
\end{figure}

We next evaluate all four algorithms across all four noise distributions at $d=20$, $K=4$, $s=9$, and $T=8{,}000$, examining both distributional robustness at the median and adaptation across non-median risk preferences. Figures~\ref{fig:on-sim-robustness} and~\ref{fig:on-sim-preferences} plot the full cumulative regret trajectories, and Table~\ref{tab:on-sim-tails} summarizes cumulative regret $R_T^\tau$ across all configurations.

\paragraph{Distributional robustness at the median.}
To separate tail robustness from objective misalignment, Figure~\ref{fig:on-sim-robustness} and Table~\ref{tab:on-sim-tails} evaluate all four algorithms at the median target $\tau=0.5$ across all four noise distributions. Under light-tailed Gaussian noise, where expected-reward and median optimal arms coincide, SA-Lasso Bandit and Hvt-UCB slightly outperform GRAB at this low dimension $d=20$. Once the noise departs from Gaussianity, however, GRAB dominates all three benchmarks across every non-Gaussian distribution. Under heavy-tailed symmetric $t_{1.5}$ noise, where expected-reward and median optimal arms still coincide, GRAB lowers cumulative regret by 29\% relative to SGD-QR, 80\% relative to Hvt-UCB, and 89\% relative to SA-Lasso Bandit, as also highlighted in the zoomed inset of Figure~\ref{fig:on-sim-robustness}. Under right- and left-skewed noise, GRAB's cumulative regret stays virtually unchanged at its Gaussian level, outperforming SGD-QR by roughly 34\% to 35\%, Hvt-UCB by 39\% to 44\%, and SA-Lasso Bandit by 53\% to 59\%. Overall, although expected-reward methods enjoy a modest efficiency gain under low-dimensional Gaussian symmetry, GRAB delivers substantially stronger robustness to heavy-tailed and skewed noise, consistent with our theoretical analysis.

\paragraph{Risk preferences across non-median quantiles.}
To assess adaptation across risk-averse and risk-seeking criteria, Figure~\ref{fig:on-sim-preferences} and Table~\ref{tab:on-sim-tails} evaluate the lower quantile $\tau=0.2$ and the upper quantile $\tau=0.8$ across all four noise distributions. GRAB achieves the lowest cumulative regret in all eight configurations, outperforming every competing benchmark. Under Gaussian noise, GRAB lowers cumulative regret by 41\% to 51\% relative to SGD-QR and by over 61\% relative to both SA-Lasso Bandit and Hvt-UCB. Under symmetric $t_{1.5}$ noise, GRAB improves over SGD-QR by 21\% to 47\%, over Hvt-UCB by 73\% to 77\%, and over SA-Lasso Bandit by 83\% to 85\%. Under skewed noise, SA-Lasso Bandit and Hvt-UCB suffer persistent linear regret from objective misalignment, while GRAB exhibits a clear mirror asymmetry: it learns rapidly in the high-density region, namely right-skewed noise at $\tau=0.2$ and left-skewed noise at $\tau=0.8$, reducing cumulative regret by 45\% to 48\% relative to SGD-QR and by over 83\% relative to both expected-reward benchmarks. In the low-density tail, namely left-skewed noise at $\tau=0.2$ and right-skewed noise at $\tau=0.8$, GRAB converges more slowly yet still attains the lowest cumulative regret and flattens into sublinear growth while SA-Lasso Bandit and Hvt-UCB climb linearly. Overall, these results demonstrate comprehensive gains across diverse risk preferences and confirm the slower learning in low-density tail regions suggested by our theory, with high-dimensional results at $d=500$ in the supplementary material showing an even wider advantage.

\begin{table}[!htbp]
\centering
\caption{Cumulative quantile regret $R_T^\tau$ across noise distributions and target quantiles ($d=20$, $K=4$, $s=9$, $T=8{,}000$).}
\label{tab:on-sim-tails}
\small\setlength{\tabcolsep}{5pt}\renewcommand{\arraystretch}{1.06}
\begin{tabular}{@{}lcrrrr@{}}
\toprule
Noise distribution & $\tau$ & GRAB & SGD-QR & SA-Lasso Bandit & Hvt-UCB \\
\midrule
\multicolumn{6}{@{}l}{\textit{Median target ($\tau=0.5$)}} \\
\addlinespace[2pt]
Gaussian & 0.5 & 40.17 $\pm$ 1.58 & 60.52 $\pm$ 1.53 & \textbf{28.61 $\pm$ 1.19} & 31.45 $\pm$ 1.14 \\
Symmetric $t_{1.5}$ & 0.5 & \textbf{46.94 $\pm$ 1.81} & 65.88 $\pm$ 1.78 & 436.32 $\pm$ 55.58 & 230.46 $\pm$ 16.27 \\
Right-skewed & 0.5 & \textbf{40.17 $\pm$ 1.88} & 60.54 $\pm$ 1.18 & 84.84 $\pm$ 6.07 & 65.88 $\pm$ 3.55 \\
Left-skewed & 0.5 & \textbf{40.44 $\pm$ 1.77} & 62.29 $\pm$ 1.51 & 98.77 $\pm$ 5.46 & 71.61 $\pm$ 2.00 \\
\midrule
\multicolumn{6}{@{}l}{\textit{Non-median targets ($\tau\in\{0.2,0.8\}$)}} \\
\addlinespace[2pt]
Gaussian & 0.2 & \textbf{41.46 $\pm$ 1.40} & 70.76 $\pm$ 1.89 & 108.46 $\pm$ 3.55 & 122.06 $\pm$ 3.87 \\
 & 0.8 & \textbf{50.70 $\pm$ 1.72} & 102.47 $\pm$ 2.56 & 140.11 $\pm$ 3.80 & 132.19 $\pm$ 2.97 \\
\addlinespace[2pt]
Symmetric $t_{1.5}$ & 0.2 & \textbf{86.88 $\pm$ 4.38} & 110.10 $\pm$ 3.67 & 508.97 $\pm$ 48.56 & 319.51 $\pm$ 16.05 \\
 & 0.8 & \textbf{92.64 $\pm$ 4.36} & 174.17 $\pm$ 5.00 & 625.01 $\pm$ 68.51 & 402.77 $\pm$ 24.14 \\
\addlinespace[2pt]
Right-skewed & 0.2 & \textbf{23.44 $\pm$ 0.95} & 45.29 $\pm$ 1.23 & 203.78 $\pm$ 10.26 & 171.96 $\pm$ 6.18 \\
 & 0.8 & \textbf{121.16 $\pm$ 5.42} & 238.57 $\pm$ 6.73 & 135.34 $\pm$ 5.53 & 141.60 $\pm$ 4.58 \\
\addlinespace[2pt]
Left-skewed & 0.2 & \textbf{119.46 $\pm$ 5.00} & 145.83 $\pm$ 3.29 & 123.48 $\pm$ 5.33 & 134.94 $\pm$ 3.30 \\
 & 0.8 & \textbf{32.41 $\pm$ 1.82} & 59.28 $\pm$ 2.29 & 240.14 $\pm$ 7.58 & 193.28 $\pm$ 4.00 \\
\bottomrule
\end{tabular}
\end{table}

\clearpage
\section{Conclusion}\label{sec:mc-conclusion}

In this paper, we study risk-aware online decision making in high-dimensional sparse linear contextual bandits by modeling a user-specified conditional quantile of the reward. This framework captures diverse risk preferences across decision makers while remaining robust to skewed and heavy-tailed noise without moment assumptions. We establish an $\Omega(\sqrt{Ts_0})$ minimax regret lower bound characterizing the fundamental learning limit, develop a nonasymptotic high-dimensional $\ell_1$-SQR estimation framework for adapted non-i.i.d.\ observations without sample splitting, and propose the exploration-free and sparsity-agnostic GRAB algorithm. Under mild regularity conditions, GRAB achieves an $\widetilde O(\sqrt{Ts_0})$ expected cumulative quantile regret upper bound with polylogarithmic dependence on $d$ and $K$, matching the lower bound up to logarithmic factors and establishing minimax optimality. Numerical experiments further verify the predicted scaling behavior and demonstrate substantial performance gains over competing benchmarks across diverse risk levels, high-dimensional contexts, and heavy-tailed or skewed environments. Finally, our work opens several promising directions for future research.

\paragraph{General tail-risk criteria.}
Our framework targets a conditional quantile, focusing on a single outcome threshold while requiring no noise moment conditions. In finance, insurance, and supply chain management, decision makers also frequently consider tail-average or coherent risk measures such as Conditional Value-at-Risk (CVaR) and spectral risk functionals, which have been studied primarily in non-contextual bandits \citep{galichet2013exploration,cassel2018general,baudry2021optimal}. Extending high-dimensional exploration-free quantile learning to contextual CVaR and broader tail-average criteria is a promising direction for future research.

\paragraph{Nonparametric risk-aware contextual bandits.}
Although the sparse linear model provides an effective structure in high dimensions, it may be vulnerable to model misspecification when conditional quantiles depend nonlinearly on the covariates. Nonparametric contextual bandits under local smoothness or intrinsic low-dimensional structure have been extensively studied for expected rewards \citep{rigollet2010nonparametric,perchet2013multi,reeve2018nearest,hu2022smooth,li2023dimension,wang2026sparkle}, whereas nonparametric risk-aware allocation has so far focused on low-dimensional settings with bounded outcomes \citep{kock2024functional}. Developing minimax-optimal nonparametric quantile contextual bandits that simultaneously guard against misspecification, mitigate the curse of dimensionality, and accommodate heavy-tailed noise remains an important theoretical challenge.

\paragraph{Batched and delayed feedback.}
Our online setting assumes that the reward of the selected arm is observed immediately after each decision. In practice, applications such as adaptive clinical trials \citep{kim2011battle}, online lending, and periodic promotional campaigns often collect feedback in batches or with operational delays, restricting policy adaptivity. While dynamic batch learning has been characterized for expected-reward sparse linear contextual bandits \citep{ren2024dynamic}, designing batch schedules and establishing minimax regret guarantees for high-dimensional conditional quantile bandits under limited adaptivity and heavy-tailed noise is a valuable direction for future work.\looseness=-1

\renewcommand{\bibfont}{\exhyphenpenalty=10000\relax\spaceskip=.39em plus .15em minus .10em\relax}
\bibliographystyle{plainnat}
\bibliography{main}

\end{document}